\documentclass[preprint,12pt,nopreprintline]{elsarticle}
\biboptions{numbers,sort&compress}

\usepackage[utf8]{inputenc}
\usepackage[T1]{fontenc}
\usepackage{lmodern}
\usepackage{amsmath,amssymb}
\usepackage{graphicx}
\usepackage{booktabs}
\usepackage[expansion=false]{microtype}
\usepackage[hypertexnames=false,hidelinks]{hyperref}
\usepackage{url}

\newcommand{\res}[1]{$#1{\times}#1$}
\begin{document}

\begin{frontmatter}

\title{Weight approximation error is a poor guide to image quality in diffusion U-Nets}

\author[gse]{Yuta Endo\corref{cor1}\fnref{orcid}}
\ead{yutaendo27st@gmail.com}
\author[ses]{Michikazu Kobayashi\fnref{orcid}}
\ead{kobayashi.michikazu@kochi-tech.ac.jp}
\cortext[cor1]{Corresponding author.}
\fntext[orcid]{ORCID: 0009-0005-2086-5663 (Endo), 0009-0002-1863-2041 (Kobayashi).}
\affiliation[gse]{organization={Graduate School of Engineering, Kochi University of Technology},
            addressline={185 Miyanokuchi, Tosayamada},
            city={Kami},
            state={Kochi},
            postcode={782-8502},
            country={Japan}}
\affiliation[ses]{organization={School of Engineering Science, Kochi University of Technology},
            addressline={185 Miyanokuchi, Tosayamada},
            city={Kami},
            state={Kochi},
            postcode={782-8502},
            country={Japan}}

\begin{abstract}
\looseness=-1 Making a trained image diffusion model smaller means deciding what to remove. Common rules keep the largest weights or directions, because these approximate the original weights best. Does a projection that approximates the weights well also preserve image quality well? We test this in convolutional diffusion models by projecting their $3{\times}3$ kernels onto low-dimensional subspaces, generating images without retraining, and comparing the approximation error with the quality of the images. The error is a poor guide, because it ignores which weights it falls on and where in the network it arises. When all kernels are projected onto one six-dimensional subspace, the principal components give the smallest error. Using one dimension to preserve the central weight of the kernel makes the error larger, yet lowers the Fr\'echet Inception Distance (FID) by $41$ to $53\%$ in six models, whereas preserving a neighboring weight instead raises it by $12$ to $27\%$. At about the same total error, changing only the outer, high-resolution stage degrades the images far more than changing only the inner, low-resolution stages. The results suggest two things that a pruning or low-rank criterion could take into account besides the size of the error: the position of a weight in its kernel, and its layer.
\end{abstract}


\end{frontmatter}

\section{Introduction}\label{sec:intro}

\begin{figure}[t]
\centering
\includegraphics[width=\linewidth]{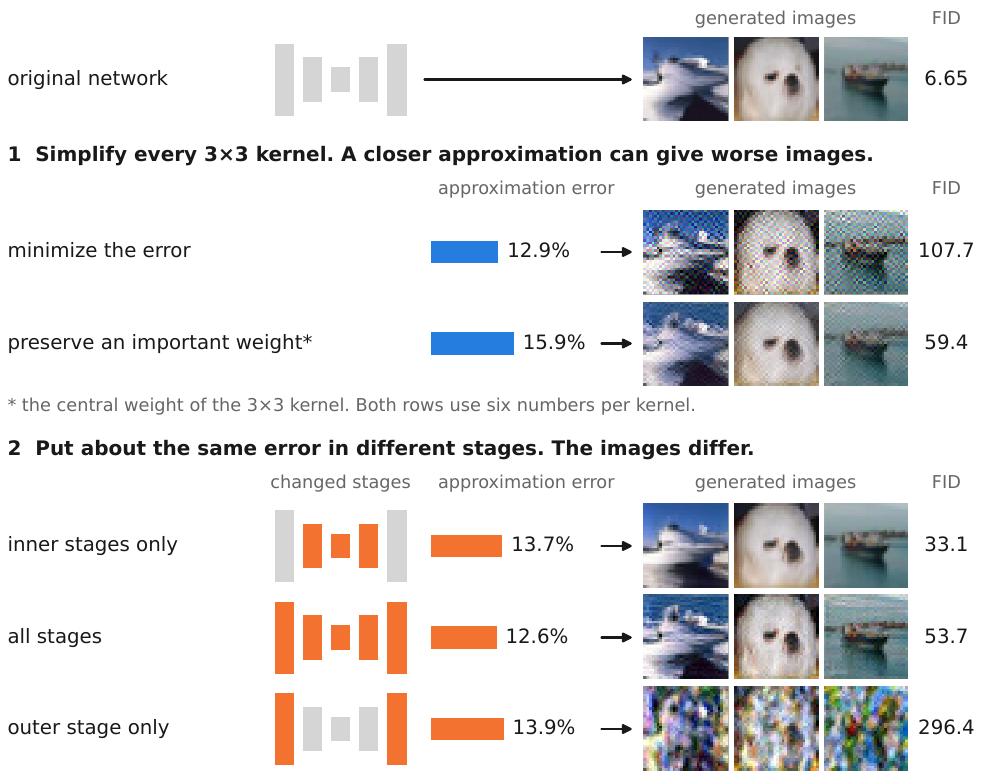}
\caption{\textbf{Image quality depends on which weights an error falls on and where in the network it arises.} (1)~All $3{\times}3$ kernels are projected onto one six-dimensional subspace: the six principal components, which give the smallest error, or the important weight (the central one) and five principal components of the rest. (2)~Each layer is projected onto its own principal components, in the orange stages only; the number of components is chosen so that the total error is about the same. The approximation error is relative to all $3{\times}3$ kernels of the network. All rows start from the same noise. FID measures how far the generated images are from real ones; lower is better. Main model (unconditional CIFAR-10, VE).}
\label{fig:concept}
\end{figure}

A trained network can be made smaller by removing part of its weights \citep{liang2021survey}. Magnitude pruning keeps the largest weights \citep{han2015pruning}, and low-rank compression, often built on the singular value decomposition \citep{chen2023joint,qi2025hierarchical}, keeps the directions with the largest sum of squares. Each gives the closest approximation of the original weights that its format allows. Both assume that a network that stays close to the original in its weights also stays close in what it does.

We ask whether this holds for image diffusion models \citep{ho2020ddpm,song2021score,karras2022edm}: \emph{does a projection that approximates the weights well also preserve image quality well?} These networks are applied dozens of times to produce one image, so their size is costly, and many are now pruned, factorized, or quantized \citep{fang2023diffpruning,kim2024bksdm,castells2024ldpruner,zavadski2026svdtrunc,xiao2026flowquant,yang2026reshape}.

Earlier studies leave this open. When classifiers are compressed to low rank, the approximation error correlates with the loss of accuracy \citep{schuurmans2023informative}, but in language models the approximation with the larger error can have the better accuracy \citep{hsu2022fwsvd}. In diffusion models, the layers near the input and output are known to be sensitive \citep{fan2025sqdm,dellolio2024mixing}, but these studies did not compare layers at a similar error.

Many diffusion models are convolutional U-Nets \citep{ronneberger2015unet}, and in the model we study most closely, $3{\times}3$ convolutions hold $85\%$ of the parameters. A $3{\times}3$ kernel is a vector of nine numbers. We project the kernels of a trained network onto a subspace, run the original sampler with no retraining, and measure the Fr\'echet Inception Distance (FID) of the images \citep{heusel2017fid}. Two results show what the approximation error misses (Figure~\ref{fig:concept}).
\begin{itemize}
\item \textbf{Which weight: in one shared subspace, preserving the central weight increases the error, yet the images degrade less.} Of all projections onto one six-dimensional subspace, the principal components have the smallest error. Using one of the six dimensions to preserve the central weight makes the error larger and lowers FID by $41$ to $53\%$ in six models. Preserving the right neighbor of the center instead raises FID in all six.
\item \textbf{Which layer: at a similar total error, changing only the outer stage degrades the images far more than changing only the inner ones.} In four CIFAR-10 models, FID is $20$ to $33$ when only the inner, low-resolution stages are changed and $296$ to $347$ when only the outer, high-resolution stage is changed.
\end{itemize}

\section{Related work}\label{sec:related}

\paragraph{Weight magnitude and importance} \citet{lecun1989brain} already ranked weights by their effect on the loss instead of their magnitude, and a similar measure now also sets how much of each layer of a classifier is pruned \citep{yang2022channel}. In classifiers, the loss caused by removing a filter is only loosely related to its magnitude \citep{molchanov2019importance}, pruning criteria improve when they include the indirect effects of a filter \citep{zheng2024direct} and its interactions with other channels \citep{ambuj2025feature}, and rounding every weight to the nearest value is not the best quantization \citep{nagel2020adaround}. For low-rank compression of classifiers, minimizing the error of the layer outputs works better than minimizing the error of the weights \citep{denton2014linear,jaderberg2014speeding}, although the error of the weights does correlate with the loss of accuracy, not significantly worse than that of the layer outputs \citep{schuurmans2023informative}. In language models, a low-rank approximation weighted by parameter importance has a larger reconstruction error but a better accuracy than the truncated singular value decomposition \citep{hsu2022fwsvd}, and pruning by activations works better than by magnitude \citep{sun2024wanda}, also in preserving the features that the model has learned \citep{borobia2026feature}. How far the error of the layer outputs lies above its minimum correlates with the perplexity of low-rank models \citep{pham2026whitener}, whereas the reconstruction error of the weights does not flag a layer whose compression ruins the model \citep{martinez2026beyond} and explains little of the loss caused by quantizing attention layers \citep{dewage2026component}. In diffusion models, magnitude was the best of three basic pruning criteria on one dataset and the worst on another \citep{fang2023diffpruning}. In text-to-image models, criteria based on curvature \citep{zhu2026obsdiff} or on the change in the output \citep{zhang2024laptop} generally work better than magnitude. In diffusion transformers, a smaller error of a quantized layer does not always mean better images \citep{chen2025qdit}, and truncating small singular values degrades quality smoothly \citep{zavadski2026svdtrunc}. For diffusion U-Nets, we compare projections that keep the same number of dimensions or have nearly the same error.

\paragraph{Structure of convolution kernels} Trained kernels have been described by their principal components \citep{gavrikov2022cnnfilterdb,yu2024decef}, covariances \citep{trockman2023covariance}, and recurring shapes \citep{babaiee2025masterkey}, and networks have been trained with kernels restricted to Gaussian derivatives \citep{jacobsen2016structured}, Fourier--Bessel or cosine bases \citep{qiu2018dcfnet,ulicny2022harmonic}, or approximate derivatives \citep{long2018pdenet}. Projecting the trained kernels of image classifiers onto three low-frequency cosines lowers the accuracy sharply, and fine-tuning recovers most of it \citep{frijaaltarac2025mechanics}. In pretrained classifiers, the weights at different locations of a $3{\times}3$ kernel contribute differently, and their contributions vary from layer to layer \citep{liu2021asks}. Pattern-based pruning always keeps the central weight of a kernel \citep{niu2020patdnn}, the central weights matter most when a classifier learns new data \citep{zhang2024center}, and in a CIFAR-10 classifier, deleting weights from the central cross of the kernels hurts more than deleting them from the corners \citep{ding2019acnet}. In that classifier, the important weights are also large. In diffusion models, preserving the central weight in one shared subspace makes the approximation worse, yet the images degrade less.

\paragraph{Parts of a diffusion U-Net} The outer layers of a diffusion U-Net are known to be sensitive. The middle stage of Stable Diffusion can be removed with little loss of quality, whereas the high-resolution stages are crucial \citep{kim2024bksdm}. Enlarging the receptive field of the convolutions in its outer blocks impairs its ability to remove noise \citep{he2024scalecrafter}, and noise in its feature maps matters less at low resolution \citep{habibian2024clockwork}. When blocks of EDM are quantized one at a time, the first and last few are generally more sensitive \citep{fan2025sqdm}, and when blocks of another CIFAR-10 model are pruned one at a time, those in the middle matter least \citep{dellolio2024mixing}. Quantization methods choose the bit width of each layer from its sensitivity \citep{sui2024bitsfusion,xiao2026flowquant}. The stages also differ in what they represent: in Stable Diffusion, the first \res{16} encoder layer preserves the semantic content of an image well \citep{bonechi2025semantic}. In U-Net GANs, the inner layers can be pruned far more than the outer ones \citep{kim2022cutinner}. In U-Nets for MRI reconstruction, deleting the same number of weights of similar magnitude degrades the images more at high than at low resolution, and the first convolution is particularly sensitive \citep{wattad2026sparsity}. We compare the stages at about the same total error.

\section{Method}\label{sec:method}

\subsection{Models}\label{sec:models}

We use six publicly released diffusion models (EDM) of \citet{karras2022edm}. Four generate \res{32} CIFAR-10 images, with or without class labels and with the NCSN++ or the DDPM++ architecture (labeled VE and VP in the release). The other two generate \res{64} FFHQ and AFHQv2 images with the DDPM++ architecture. The main model is the unconditional CIFAR-10 VE model, which has $5.3$ million $3{\times}3$ kernels in $70$ convolution layers.

Each U-Net is organized in resolution stages. The CIFAR-10 models have three: \res{32} at the input and output, \res{16}, and \res{8} in the innermost part. The \res{64} models have one more stage at the input and output. We call the stage with the highest resolution the \emph{outer stage} and the others the \emph{inner stages}.

\subsection{Approximation error}\label{sec:projection}

Write each $3{\times}3$ kernel as a vector $k\in\mathbb{R}^9$ and let $k'$ be the vector that replaces it. The \emph{approximation error} is the relative squared error of the weights,
\begin{equation}\label{eq:error}
\varepsilon=\frac{\sum_k \|k-k'\|^2}{\sum_k \|k\|^2},
\end{equation}
where the sums run over all $3{\times}3$ kernels of the network, also when only some layers are changed. We call the sum of squared weights the \emph{weight energy}. In most experiments $k'=Pk$, where $P$ is the orthogonal projection onto a subspace. All other parameters stay unchanged. As in pruning without retraining \citep{ashouri2019retraining}, the networks are not fine-tuned, so the images show the effect of the change alone.

\subsection{Approximations}\label{sec:subspaces}

Five approximations each project all kernels onto one shared six-dimensional subspace.
\begin{itemize}
\item \textbf{Principal components.} The six leading eigenvectors of $\sum_k kk^\top$, computed for each model. No other six-dimensional subspace has a smaller error.
\item \textbf{Central weight and five components.} One dimension is the central weight, which the projection leaves unchanged. The other five are the leading principal components of the kernels with the center set to zero. No other six-dimensional subspace that contains the central weight has a smaller error.
\item \textbf{Neighboring weight and five components.} The same construction with the weight to the right of the center, as a control. In the main model, we also use each of the other seven weights.
\item \textbf{Finite difference.} Six fixed stencils: discrete forms of a function value and its derivatives up to second order. They leave the central weight unchanged and are not fitted to the network.
\item \textbf{Low-frequency cosine.} The six lowest-frequency elements of the discrete cosine transform on the $3{\times}3$ grid.
\end{itemize}
\ref{app:subspaces} lists the stencils. Two common compression rules use no shared subspace: the principal components of each layer, and the largest weights of each kernel, with the others set to zero. For each rule, we also measure a version in which one of the six is the central weight. With the two rules we also change only the outer or only the inner stages and choose the number of dimensions kept so that the total errors come close.

\subsection{Image generation and evaluation}\label{sec:fid}

We generate images with the deterministic sampler of \citet{karras2022edm} at $18$ steps and compute FID with their code and reference statistics (\ref{app:implementation}). Every modified network receives the same initial noise as the original one. FID uses $5{,}000$ images for CIFAR-10 and $2{,}000$ for FFHQ and AFHQv2. FID is biased upward for small samples \citep{binkowski2018demystifying}, so we compare only values obtained with the same number of images; with $50{,}000$ images the main model reproduces the published FID (\ref{app:fid}). For the main model, the standard deviation over five disjoint sets of initial noise is about $0.5$ or less. We also compare $1{,}000$ images one by one with those that the original network makes from the same noise, by their peak signal-to-noise ratio (PSNR).

\section{Results}\label{sec:results}

\subsection{In one shared subspace, the images degrade less when the central weight is preserved}\label{sec:best}

\begin{table}[tb]
\centering
\footnotesize
\caption{\textbf{In one shared subspace, preserving the central weight gives better images than the principal components in all six models, although the approximation error is larger.} FID after approximating all $3{\times}3$ kernels. The error is that of the main model (first column of FIDs); \ref{app:energy} gives it for all models. Bold marks the lowest FID among the shared six-dimensional subspaces. A dash means not measured.}
\label{tab:main}
\setlength{\tabcolsep}{2.6pt}
\begin{tabular}{@{}lccccccc@{}}
\toprule
 & & \multicolumn{4}{c}{CIFAR-10} & & \\
\cmidrule(lr){3-6}
 & Error & \multicolumn{2}{c}{VE} & \multicolumn{2}{c}{VP} & FFHQ & AFHQv2 \\
Dimensions kept & (\%) & uncond. & cond. & uncond. & cond. & & \\
\midrule
Original network & $\phantom{0}0\phantom{.0}$ & $\phantom{00}6.65$ & $\phantom{00}6.58$ & $\phantom{00}6.64$ & $\phantom{00}6.53$ & $\phantom{0}10.16$ & $\phantom{00}6.73$ \\
\midrule
\multicolumn{8}{@{}l}{\emph{Same six dimensions in every kernel}} \\
\hspace{0.5em}Principal components & $12.9$ & $107.7$ & $102.4$ & $109.4$ & $103.3$ & $174.3$ & $138.4$ \\
\hspace{0.5em}Center + $5$ components & $15.9$ & $\mathbf{\phantom{0}59.4}$ & $\mathbf{\phantom{0}60.4}$ & $\mathbf{\phantom{0}60.6}$ & $\mathbf{\phantom{0}59.8}$ & $\mathbf{\phantom{0}95.3}$ & $\mathbf{\phantom{0}65.7}$ \\
\hspace{0.5em}Neighbor + $5$ components & $15.6$ & $120.2$ & $129.7$ & $128.7$ & $128.7$ & $212.3$ & $163.7$ \\
\hspace{0.5em}Finite difference & $16.3$ & $\phantom{0}68.2$ & $\phantom{0}72.1$ & $\phantom{0}71.6$ & $\phantom{0}73.1$ & $158.3$ & $\phantom{0}82.6$ \\
\hspace{0.5em}Low-frequency cosine & $13.7$ & $138.8$ & $134.4$ & $138.5$ & $136.0$ & $194.0$ & $169.6$ \\
\addlinespace
\multicolumn{8}{@{}l}{\emph{Same eight dimensions in every kernel}} \\
\hspace{0.5em}Principal components & $\phantom{0}3.2$ & $\phantom{0}99.0$ & $100.2$ & $\phantom{0}99.7$ & $102.0$ & --- & --- \\
\hspace{0.5em}Center + $7$ components & $\phantom{0}4.7$ & $\phantom{0}26.3$ & $\phantom{0}18.8$ & $\phantom{0}23.0$ & $\phantom{0}17.1$ & --- & --- \\
\addlinespace
\multicolumn{8}{@{}l}{\emph{Six dimensions, chosen separately}} \\
\hspace{0.5em}Components of each layer & $12.6$ & $\phantom{0}53.7$ & $\phantom{0}34.4$ & $\phantom{0}52.2$ & $122.3$ & $\phantom{0}93.5$ & $\phantom{0}26.6$ \\
\hspace{1.5em}center + $5$ components & $15.2$ & $\phantom{0}51.1$ & $\phantom{0}33.5$ & $\phantom{0}49.3$ & $\phantom{0}53.0$ & $\phantom{0}75.5$ & $\phantom{0}58.9$ \\
\hspace{0.5em}Largest weights of each kernel & $\phantom{0}4.4$ & $\phantom{0}37.8$ & $\phantom{0}28.1$ & $\phantom{0}51.2$ & $\phantom{0}28.2$ & $189.6$ & $\phantom{0}71.2$ \\
\hspace{1.5em}center + $5$ largest weights & $\phantom{0}5.3$ & $\phantom{0}37.3$ & $\phantom{0}26.2$ & $\phantom{0}48.0$ & $\phantom{0}26.3$ & $231.9$ & $\phantom{0}68.0$ \\
\bottomrule
\end{tabular}
\end{table}

\begin{figure}[tb]
\centering
\includegraphics[width=0.94\linewidth]{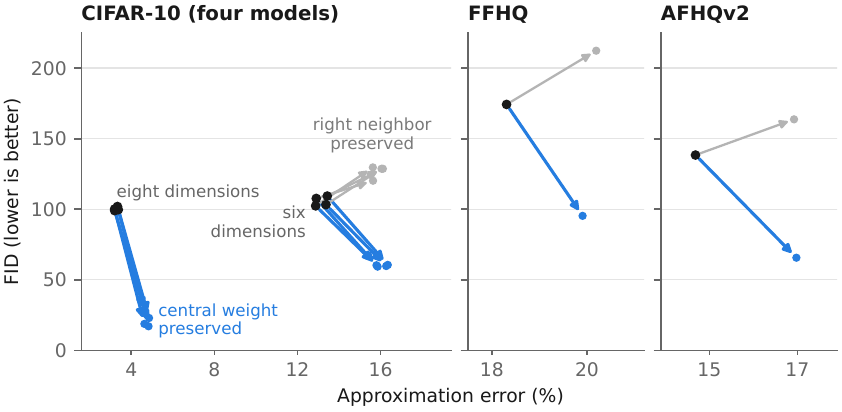}
\caption{\textbf{In one shared subspace, preserving the central weight makes the error larger, yet the images degrade less in every model.} Black points are principal components. Arrows lead to the subspace of the same dimension that contains the central weight (blue) or its right neighbor (gray).}
\label{fig:scatter}
\end{figure}

Using one of the six dimensions to preserve the central weight raises the error in the main model from $12.9$ to $15.9\%$ and lowers FID from $107.7$ to $59.4$ (Table~\ref{tab:main}). In all six models (Figure~\ref{fig:scatter}), the error rises by $1.6$ to $3.0$ points and FID falls by $41$ to $53\%$. The images also stay closer to those of the original network: PSNR rises by $2.7$ to $5.9$~dB (\ref{app:energy}).

To test whether preserving any one weight has this effect, we preserve the right neighbor instead of the center. The two errors differ by at most $0.3$ points. Compared with the principal components, FID is $12$ to $27\%$ higher, and PSNR changes by $-0.8$ to $1.1$~dB. In the main model, each of the other seven weights, preserved in the same way, gives an FID of $125$ to $133$ (Table~\ref{tab:controls}).

To see whether a smaller error is enough, we keep eight of the nine principal components. The error is then only $3\%$, yet FID stays near $100$ in all four CIFAR-10 models. The seventh and eighth components are zero at the center and recover none of the central weight. The central weight and seven components have an error of $5\%$ and an FID of $17$ to $26$.

The finite-difference subspace, which also contains the central weight, is not fitted to the weights and has the largest error of the five shared subspaces in every model. It still gives a lower FID than the principal components in all six. The low-frequency cosine subspace differs from it in a single direction (Figure~\ref{fig:sixth}), has a smaller error, and gives about twice its FID in five models.

Choosing the dimensions separately for each layer or kernel lowers the error, and in most cases also FID. In the FFHQ model, the six largest weights of each kernel have the smallest error, $3.7\%$, and give twice the FID of the central weight and five components, whose error is five times as large.

With these two compression rules, preserving the central weight raises the error in all twelve cases and lowers FID in ten, usually by less than $7\%$. In the other two, FID rises from $26.6$ to $58.9$ (components of each layer, AFHQv2) and from $189.6$ to $231.9$ (largest weights, FFHQ). Consider every pair of the nine approximations in Table~\ref{tab:main} for each model. When both or neither preserve the central weight, the smaller error goes with the lower FID in $81$ of $96$ pairs; when only one does, in $52$ of $120$.

\subsection{At a similar error, changing the outer stage degrades the images far more}\label{sec:resolution}

\begin{table}[tb]
\centering
\footnotesize
\caption{\textbf{At about the same total error, the images degrade far less when only the inner stages are changed.} FID of the CIFAR-10 models. The number of dimensions kept in the changed layers is given in parentheses. The error is relative to all $3{\times}3$ kernels of the network; the range covers the four models.}
\label{tab:place}
\setlength{\tabcolsep}{5pt}
\begin{tabular}{@{}lccccc@{}}
\toprule
 & Error & \multicolumn{2}{c}{VE} & \multicolumn{2}{c}{VP} \\
Changed stages & (\%) & uncond. & cond. & uncond. & cond. \\
\midrule
\multicolumn{6}{@{}l}{\emph{Principal components of each layer}} \\
\hspace{0.5em}Inner stages only (5) & $13.7$--$13.9$ & $\phantom{0}33.1$ & $\phantom{0}20.4$ & $\phantom{0}32.3$ & $\phantom{0}20.6$ \\
\hspace{0.5em}All stages (6) & $12.6$--$13.1$ & $\phantom{0}53.7$ & $\phantom{0}34.4$ & $\phantom{0}52.2$ & $122.3$ \\
\hspace{0.5em}Outer stage only (3) & $13.8$--$14.5$ & $296.4$ & $305.8$ & $327.9$ & $346.7$ \\
\addlinespace
\multicolumn{6}{@{}l}{\emph{Principal components of each layer, six in one stage}} \\
\hspace{0.5em}Innermost stage only (6) & $3.7$--$3.9$ & $\phantom{00}7.2$ & $\phantom{00}6.8$ & $\phantom{00}7.3$ & $\phantom{00}6.8$ \\
\hspace{0.5em}Outer stage only (6) & $4.5$--$4.7$ & $\phantom{0}31.6$ & $\phantom{0}22.4$ & $\phantom{0}28.2$ & $\phantom{0}84.6$ \\
\addlinespace
\multicolumn{6}{@{}l}{\emph{Largest weights of each kernel}} \\
\hspace{0.5em}Inner stages only (5) & $5.2$--$5.4$ & $\phantom{0}16.0$ & $\phantom{0}13.4$ & $\phantom{0}15.4$ & $\phantom{0}13.7$ \\
\hspace{0.5em}All stages (6) & $4.4$ & $\phantom{0}37.8$ & $\phantom{0}28.1$ & $\phantom{0}51.2$ & $\phantom{0}28.2$ \\
\hspace{0.5em}Outer stage only (4) & $5.5$--$5.6$ & $\phantom{0}64.7$ & $\phantom{0}39.6$ & $182.7$ & $\phantom{0}76.5$ \\
\bottomrule
\end{tabular}
\end{table}

We now place about the same total error in different stages (Table~\ref{tab:place}). In the CIFAR-10 models, each stage holds about a third of the weight energy, so the outer stage alone and the inner stages alone can both reach this error. With the principal components of each layer, FID is $20$ to $33$ when only the inner stages are changed and $296$ to $347$ when only the outer stage is changed. Keeping the largest weights of each kernel gives the same order, $13$ to $16$ against $40$ to $183$. Spreading the change over all stages lies in between in all eight cases, although its error is the smallest of the three. The same projection, six components per layer, gives an FID of $22$ to $85$ in the outer stage alone and about $7$ in the innermost stage alone. An outer kernel is applied at $16$ times as many positions as one in the \res{8} stage; relative to this number of uses, the \res{16} stage of the main model is the most sensitive (Table~\ref{tab:stages}).

In the \res{64} models, the outer stage holds only $8$ to $9\%$ of the weight energy and cannot reach such an error, but a much smaller one degrades the images. Projecting each layer of the outer stage onto its own six principal components causes an error of $1.3\%$ in the FFHQ and $1.2\%$ in the AFHQv2 model and raises FID by $19.5$ and $6.3$. The same projection of the innermost stage causes errors of $5.5$ and $5.0\%$ and raises FID by only $2.8$ and $1.2$. A large enough error degrades the images in the inner stages, too (Table~\ref{tab:place64}).

Projecting only the last convolution onto the six shared principal components causes an error below $0.001\%$ and gives an FID of $80$ to $122$ in the six models (\ref{app:layers}). In the CIFAR-10 models, this is as high as projecting all layers; projecting all the others gives $97$ to $103$, far above the $59$ to $61$ of the central weight and five components (Table~\ref{tab:main}).

\subsection{What the approximation error leaves out}\label{sec:direction}

\begin{figure}[tb]
\centering
\includegraphics[width=0.96\linewidth]{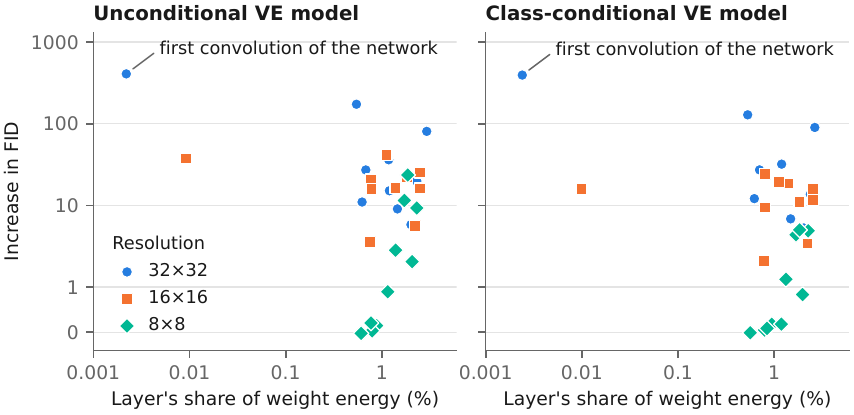}
\caption{\textbf{Across the network, the weight energy of a layer does not tell how much the images depend on it.} Each point is one layer. Its height is the increase in FID when the finite-difference subspace is removed from that layer alone, on a logarithmic scale above $1$.}
\label{fig:layers}
\end{figure}

\paragraph{The central weight} The center of a kernel multiplies the current pixel, and the other eight weights bring in its neighbors. To isolate its effect, we projected the CIFAR-10 VE models and then changed only the central weights (Table~\ref{tab:controls}). After projection onto the principal components, restoring the original central weights lowers FID from $107.7$ to $91.8$ and from $102.4$ to $85.2$, a third and two fifths of the gain in Table~\ref{tab:main}, and leaves PSNR about the same. After projection onto the finite-difference subspace, replacing the central weights by those of the principal-component projection raises FID from $68.2$ to $180.4$ and from $72.1$ to $187.4$, while the error grows by less than one point. Setting the central weights of the original main model to zero gives an FID of $423.3$ (\ref{app:directions}).

\paragraph{The layer} We changed ten randomly drawn layers of each stage, one at a time, more strongly than above: we removed the finite-difference subspace, which holds most of the weight energy (Figure~\ref{fig:layers}). Over the thirty layers, the weight energy and the increase in FID are uncorrelated (Spearman $-0.03$ in the unconditional and $-0.07$ in the class-conditional VE model). Among them, the first convolution holds $0.002\%$ of the weight energy, and changing it alone raises FID by $408$ and $395$.

\section{Discussion}\label{sec:discussion}

\paragraph{Consequences for compression} The approximation error counts all weights of a kernel and all layers alike. A $3{\times}3$ convolution is the sum of a $1{\times}1$ convolution with the central weights and a remainder with an empty center. Keeping the first part exactly and compressing only the remainder worked best among the shared subspaces, and it reduced the loss of image quality in ten of twelve cases with the two compression rules (Table~\ref{tab:main}). Both parts of this construction matter. Restoring the central weights after the principal-component projection, which can only lower the error, recovers a third to two fifths of the gain (Table~\ref{tab:controls}); the rest comes from choosing the other five dimensions for the eight neighbors alone. Across the network, the outer stage should be changed least, in line with studies that quantized or pruned one block at a time \citep{fan2025sqdm,dellolio2024mixing}.

\paragraph{Finite differences in trained kernels} The kernels of these models are aligned with finite differences: $79$ to $84\%$ of the weight energy lies in the finite-difference subspace, against $67\%$ for random kernels (\ref{app:subspaces}). The cosine subspace contains discrete forms of the same derivatives and holds even more of the energy, yet it gives worse images in all six models. Of the two, only the finite-difference subspace contains the central weight.

\section{Limitations}\label{sec:limitations}

The six models belong to one family of U-Nets and generate images of \res{32} or \res{64} pixels. We measured the networks directly after the change, and fine-tuning could narrow the differences. The kernel analysis applies to networks with $3{\times}3$ convolutions, not to diffusion transformers.

\section{Conclusion}\label{sec:conclusion}

We projected the $3{\times}3$ kernels of six diffusion U-Nets onto low-dimensional subspaces and compared the approximation error with the quality of the images. In one shared subspace, preserving the central weight increased the error, yet the images degraded less. At about the same total error in the CIFAR-10 models, changing only the outer stage degraded the images far more than changing only the inner stages.

What a diffusion U-Net can lose depends not only on how much its weights change but also on which weights change and where. A better criterion could weight the error by the layer, as Hessian-based quantization does \citep{dong2020hawqv2}, and by the position in the kernel, and predict image quality before any image is generated. Such a criterion can be tested on the networks compared here, which have similar errors and very different FIDs.

\section*{CRediT authorship contribution statement}

\textbf{Yuta Endo:} Conceptualization, Methodology, Software, Investigation, Formal analysis, Writing -- original draft. \textbf{Michikazu Kobayashi:} Supervision, Validation, Writing -- review and editing.

\section*{Declaration of competing interest}

The authors declare that they have no known competing financial interests or personal relationships that could have appeared to influence the work reported in this paper.

\section*{Funding}

This research did not receive any specific grant from funding agencies in the public, commercial, or not-for-profit sectors.

\section*{Data availability}

All diffusion models analyzed in this paper are the officially released EDM checkpoints (\url{https://github.com/NVlabs/edm}); no new training was performed. The projection and analysis scripts and the FID measurements behind the tables and figures are provided as supplementary material and will be deposited in a public repository with a DOI upon acceptance.

\section*{Declaration of generative AI and AI-assisted technologies in the manuscript preparation process}

During the preparation of this work the authors used Claude Fable 5.2 (Anthropic) for literature search, for planning experiments, for writing and running the scripts of the experiments, analyses, and figures, and for drafting and editing the manuscript, in all cases under the direction of the authors. All reported numbers come from measurements made with these scripts on the authors' hardware. After using this tool, the authors reviewed and edited the content as needed and take full responsibility for the content of the published article.

\section*{Acknowledgments}

We thank the authors of EDM for releasing their trained models.

\setlength{\bibsep}{4pt plus 1pt}
\bibliographystyle{elsarticle-num-names}
\bibliography{references}

\appendix
\counterwithin*{table}{section}\counterwithin*{figure}{section}
\renewcommand{\theHtable}{\Alph{section}.\arabic{table}}\renewcommand{\theHfigure}{\Alph{section}.\arabic{figure}}

\section{The subspaces}\label{app:subspaces}

\begin{figure}[ht]
\centering
\includegraphics[width=\linewidth]{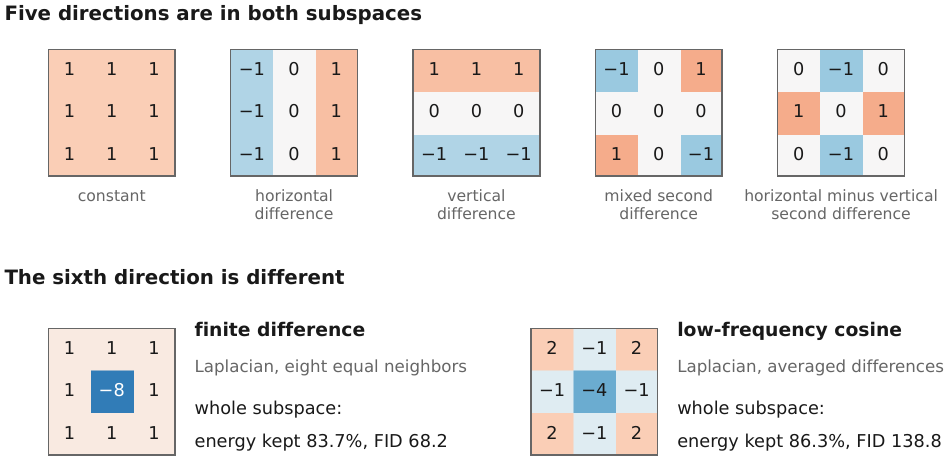}
\caption{\textbf{Two subspaces that differ in one direction.} The finite-difference and low-frequency cosine subspaces share the five stencils in the top row. Their sixth directions are two discrete forms of the Laplacian. In the main model, the one that puts more weight on the center keeps less energy and gives half the FID.}
\label{fig:sixth}
\end{figure}

A projection with approximation error $\varepsilon$ keeps the fraction $1-\varepsilon$ of the weight energy. Kernels drawn at random without a preferred direction would keep $6/9\approx 67\%$ in every six-dimensional subspace.

The six finite-difference stencils are the constant, the horizontal and vertical first differences, the mixed second difference, the horizontal minus the vertical second difference, and the eight-neighbor Laplacian. Within each of the two subspaces, the stencils in Figure~\ref{fig:sixth} are orthogonal, and after normalization they form an orthonormal basis. The horizontal and vertical second derivatives enter through their sum, the Laplacian, and their difference. First differences are averaged with equal weights over the three rows or columns (Prewitt stencils).

The three directions orthogonal to the finite-difference subspace are
\[
\begin{pmatrix}-1&0&1\\ 2&0&-2\\ -1&0&1\end{pmatrix},\qquad
\begin{pmatrix}-1&2&-1\\ 0&0&0\\ 1&-2&1\end{pmatrix},\qquad
\begin{pmatrix}1&-1&1\\ -1&0&-1\\ 1&-1&1\end{pmatrix}.
\]
The first two are mixed third differences, and they are orthogonal to the cosine subspace as well. The third is a checkerboard pattern with an empty center. The cosine subspace drops a checkerboard pattern with a filled center instead.

Applied to a smooth function $f$ on a grid with unit spacing, both versions of the Laplacian in Figure~\ref{fig:sixth} give $3(\partial_x^2 f+\partial_y^2 f)$ to leading order.

For the unconditional CIFAR-10 VE model, the principal components hold $26.2$, $16.3$, $13.9$, $12.7$, $9.7$, $8.3$, $5.0$, $4.7$, and $3.2\%$ of the energy. The cosines of the principal angles between the leading six and the finite-difference subspace are $1.00$, $1.00$, $1.00$, $0.99$, $0.99$, and $0.83$, so these two subspaces also differ mainly in one direction. The finite-difference subspace contains the central weight because the central weight is a combination of the constant stencil and the Laplacian. The eigenvectors are computed without subtracting the mean kernel. Of a kernel whose only nonzero entry is the center, the principal components keep $72\%$ of the energy and the cosine subspace $56\%$.

\section{Approximation errors and image similarity}\label{app:energy}

Table~\ref{tab:errors} gives the approximation errors of all six models and the PSNR of their images. No \res{64} images were generated with the eight-dimensional subspaces.

\begin{table}[ht]
\centering
\footnotesize
\caption{\textbf{In one shared subspace, preserving the central weight increases the error and brings the images closer to those of the original network.} Values for the approximations of Table~\ref{tab:main}. PSNR compares $1{,}000$ images with those that the original network makes from the same noise; higher is more similar. A dash means not measured.}
\label{tab:errors}
\setlength{\tabcolsep}{3.5pt}
\begin{tabular}{@{}lcccccc@{}}
\toprule
 & \multicolumn{4}{c}{CIFAR-10} & & \\
\cmidrule(lr){2-5}
 & \multicolumn{2}{c}{VE} & \multicolumn{2}{c}{VP} & FFHQ & AFHQv2 \\
Dimensions kept & uncond. & cond. & uncond. & cond. & & \\
\midrule
\multicolumn{7}{@{}l}{\emph{Approximation error (\%)}} \\
\hspace{0.5em}Principal components & $12.9$ & $12.9$ & $13.4$ & $13.4$ & $18.3$ & $14.7$ \\
\hspace{0.5em}Center + $5$ components & $15.9$ & $15.8$ & $16.3$ & $16.3$ & $19.9$ & $17.0$ \\
\hspace{0.5em}Neighbor + $5$ components & $15.6$ & $15.6$ & $16.1$ & $16.0$ & $20.2$ & $16.9$ \\
\hspace{0.5em}Finite difference & $16.3$ & $16.3$ & $16.8$ & $16.7$ & $20.8$ & $17.4$ \\
\hspace{0.5em}Low-frequency cosine & $13.7$ & $13.7$ & $14.2$ & $14.2$ & $20.4$ & $15.6$ \\
\hspace{0.5em}Principal components (8) & $\phantom{0}3.2$ & $\phantom{0}3.2$ & $\phantom{0}3.4$ & $\phantom{0}3.3$ & $\phantom{0}5.4$ & $\phantom{0}3.7$ \\
\hspace{0.5em}Center + $7$ components & $\phantom{0}4.7$ & $\phantom{0}4.6$ & $\phantom{0}4.9$ & $\phantom{0}4.8$ & $\phantom{0}6.3$ & $\phantom{0}5.3$ \\
\hspace{0.5em}Components of each layer & $12.6$ & $12.6$ & $13.1$ & $13.1$ & $17.4$ & $14.2$ \\
\hspace{1.5em}center + $5$ components & $15.2$ & $15.1$ & $15.8$ & $15.7$ & $19.2$ & $16.6$ \\
\hspace{0.5em}Largest weights of each kernel & $\phantom{0}4.4$ & $\phantom{0}4.4$ & $\phantom{0}4.4$ & $\phantom{0}4.4$ & $\phantom{0}3.7$ & $\phantom{0}3.9$ \\
\hspace{1.5em}center + $5$ largest weights & $\phantom{0}5.3$ & $\phantom{0}5.3$ & $\phantom{0}5.2$ & $\phantom{0}5.3$ & $\phantom{0}4.4$ & $\phantom{0}4.8$ \\
\midrule
\multicolumn{7}{@{}l}{\emph{PSNR (dB)}} \\
\hspace{0.5em}Principal components & $16.1$ & $16.9$ & $16.5$ & $17.0$ & $15.8$ & $17.4$ \\
\hspace{0.5em}Center + $5$ components & $22.0$ & $22.3$ & $22.1$ & $22.5$ & $19.8$ & $20.1$ \\
\hspace{0.5em}Neighbor + $5$ components & $16.8$ & $17.0$ & $16.9$ & $17.0$ & $16.8$ & $16.6$ \\
\hspace{0.5em}Finite difference & $21.6$ & $21.9$ & $21.7$ & $21.9$ & $19.8$ & $20.0$ \\
\hspace{0.5em}Low-frequency cosine & $15.3$ & $15.6$ & $15.6$ & $16.0$ & $15.6$ & $16.6$ \\
\hspace{0.5em}Principal components (8) & $19.1$ & $19.3$ & $19.3$ & $19.3$ & --- & --- \\
\hspace{0.5em}Center + $7$ components & $24.3$ & $26.1$ & $24.8$ & $26.2$ & --- & --- \\
\hspace{0.5em}Components of each layer & $21.4$ & $23.7$ & --- & --- & --- & --- \\
\hspace{1.5em}center + $5$ components & $21.1$ & $23.1$ & --- & --- & --- & --- \\
\hspace{0.5em}Largest weights of each kernel & $17.7$ & $18.3$ & --- & --- & --- & --- \\
\hspace{1.5em}center + $5$ largest weights & $18.0$ & $18.7$ & --- & --- & --- & --- \\
\bottomrule
\end{tabular}
\end{table}

The finite-difference subspace keeps $79$ to $84\%$ of the weight energy of the six models. When the kept fraction is averaged over kernels, so that small and large kernels count equally, it is $77$ to $81\%$. Alignment with this subspace is not specific to diffusion models: the kernel average is $86.4\%$ for ResNet-50, $88.8\%$ for ResNet-18, and $89.3\%$ for VGG-16, all trained on ImageNet.

\section{Further projection results}\label{app:fid}

Table~\ref{tab:endpoints} reports the finite-difference projection for the six models and for the ImageNet model of the same release, which has another architecture (ADM) \citep{dhariwal2021adm}. Everywhere, keeping the subspace gives a much lower FID than removing it, and the FIDs of the projected networks change by less than $6$ between $5{,}000$ and $50{,}000$ images. The FID of $1.97$ for the main model with $50{,}000$ images agrees with the published $1.98$.

\begin{table}[ht]
\centering
\small
\caption{\textbf{Keeping the finite-difference subspace preserves far more quality than removing it, in every model.} FID after projecting all $3{\times}3$ kernels.}
\label{tab:endpoints}
\begin{tabular}{@{}lcccc@{}}
\toprule
Model & Images & Original & Kept & Removed \\
\midrule
CIFAR-10 unconditional, VE & 50{,}000 & $1.97$ & $63.3$ & $397.0$ \\
CIFAR-10 unconditional, VE & 5{,}000 & $6.65$ & $68.2$ & $397.8$ \\
CIFAR-10 unconditional, VP & 50{,}000 & $1.96$ & $65.9$ & $390.0$ \\
CIFAR-10 unconditional, VP & 5{,}000 & $6.64$ & $71.6$ & $390.8$ \\
CIFAR-10 conditional, VE & 5{,}000 & $6.58$ & $72.1$ & $391.4$ \\
CIFAR-10 conditional, VP & 5{,}000 & $6.53$ & $73.1$ & $389.1$ \\
FFHQ, VP & 2{,}000 & $10.16$ & $158.3$ & $448.8$ \\
AFHQv2, VP & 2{,}000 & $6.73$ & $82.6$ & $367.9$ \\
ImageNet, ADM & 2{,}000 & $20.11$ & $128.3$ & $418.2$ \\
\bottomrule
\end{tabular}
\end{table}

\begin{figure}[ht]
\centering
\includegraphics[width=\linewidth]{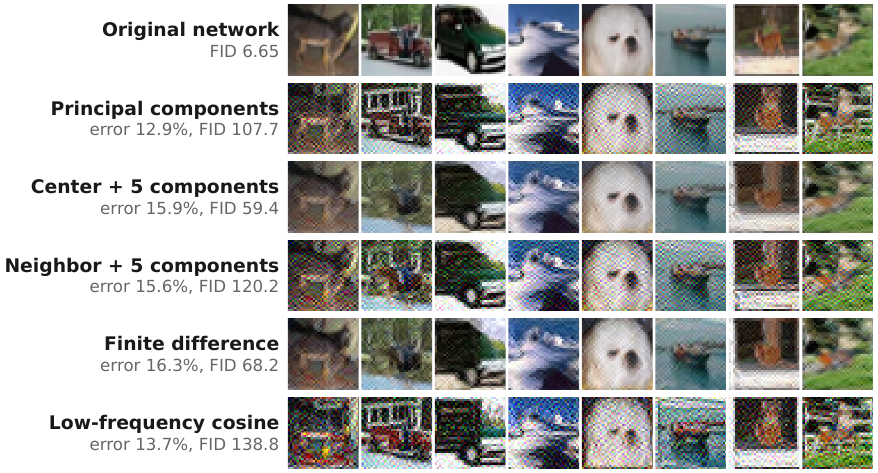}
\caption{\textbf{The noise in the images grows with the FID, not with the approximation error.} Uncurated samples from the main model after all its $3{\times}3$ kernels are projected onto a six-dimensional subspace. Each column starts from the same initial noise. Here ``error'' is the approximation error.}
\label{fig:samples}
\end{figure}

Figure~\ref{fig:samples} shows samples. With all five six-dimensional subspaces, most images keep their overall layout and gain noise at the scale of single pixels. None of the subspaces preserves the original quality, so the three directions they drop also affect the images.

Table~\ref{tab:controls} collects further projections of the CIFAR-10 VE models. For the main model, it includes the subspaces that preserve one of the eight weights around the center instead: the four that share an edge with the center and the four corners. Each range covers the four positions. The errors are $15.6$ to $15.9\%$ for the edge weights and $14.6\%$ for the corners. Random subspaces are drawn uniformly from all subspaces of a given dimension \citep{mezzadri2007haar}. Removing a random three-dimensional subspace is the same as keeping a random six-dimensional one. All ten eight-dimensional random subspaces, which drop a single direction, give a higher FID than the finite-difference subspace, which drops three. Removing a subspace also shrinks the kernels. Rescaling each kernel to its original norm after removing the finite-difference subspace changes the FID only from $397.8$ to $357.4$, so most of the loss comes from the missing directions.

\begin{table}[ht]
\centering
\footnotesize
\caption{\textbf{Subspaces and random controls in the CIFAR-10 VE models.} FID after projecting all $3{\times}3$ kernels. In the indented rows, only the central weights differ: replaced by those of the principal-component projection, or restored to the original ones. PSNR is that of the kept subspace, as in Table~\ref{tab:errors}. Random rows give mean $\pm$ standard deviation and range over ten draws.}
\label{tab:controls}
\setlength{\tabcolsep}{4pt}
\begin{tabular}{@{}lcccc@{}}
\toprule
 & & \multicolumn{2}{c}{Kept} & Removed \\
\cmidrule(lr){3-4}
Projection & Images & FID & PSNR (dB) & FID \\
\midrule
\multicolumn{5}{@{}l}{\emph{Unconditional}} \\
Finite difference & 5{,}000 & $68.2$ & $21.6$ & $397.8$ \\
\hspace{0.5em}center replaced & 5{,}000 & $180.4$ & $17.2$ & --- \\
Principal components & 5{,}000 & $107.7$ & $16.1$ & $382.6$ \\
\hspace{0.5em}center restored & 5{,}000 & $91.8$ & $15.9$ & --- \\
Edge + $5$ components & 5{,}000 & $120.2$--$133.0$ & $16.0$--$16.8$ & --- \\
Corner + $5$ components & 5{,}000 & $125.8$--$131.7$ & $14.6$--$14.7$ & --- \\
Low-frequency cosine & 5{,}000 & $138.8$ & $15.3$ & $369.1$ \\
Random, 6 dimensions & 2{,}000 & $293\pm52$ \ $[200,372]$ & --- & $388\pm47$ \ $[318,465]$ \\
Random, 1 dimension & 5{,}000 & --- & --- & $197\pm88$ \ $[77,381]$ \\
Random, 2 dimensions & 5{,}000 & --- & --- & $272\pm60$ \ $[183,353]$ \\
Random, 3 dimensions & 5{,}000 & --- & --- & $320\pm72$ \ $[197,406]$ \\
\midrule
\multicolumn{5}{@{}l}{\emph{Class-conditional}} \\
Finite difference & 5{,}000 & $72.1$ & $21.9$ & $391.4$ \\
\hspace{0.5em}center replaced & 5{,}000 & $187.4$ & $17.4$ & --- \\
Principal components & 5{,}000 & $102.4$ & $16.9$ & $377.7$ \\
\hspace{0.5em}center restored & 5{,}000 & $85.2$ & $17.0$ & --- \\
\bottomrule
\end{tabular}
\end{table}

Among the ten random subspaces of each kind, the energy kept and the FID have Spearman correlations of $-0.36$, $-0.67$, and $-0.62$ when one, two, and three dimensions are removed. Energy thus carries some information about random directions, but it does not identify the best subspace. For the fraction of the central weight kept, the correlations are $-0.75$, $0.67$, and $-0.49$, so this fraction alone does not predict FID either.

To measure sampling noise, we regenerated $5{,}000$ images from five disjoint sets of initial noise. The mean and standard deviation of FID are $6.69\pm0.08$ for the original network, $67.9\pm0.5$ with the finite-difference subspace kept, $398.2\pm0.3$ with it removed, and $282.7\pm0.4$ and $380.8\pm0.3$ with one random six-dimensional subspace kept and removed. For the principal components in the FFHQ model, a second set of $2{,}000$ noise samples gives $174.8$ instead of $174.3$.

\section{Directions within the finite-difference subspace}\label{app:directions}

The finite-difference subspace splits into three orthogonal parts: the central weight (one dimension), the two first differences, and three patterns on the eight neighbors with an empty center. Table~\ref{tab:directions} reports the FID when one part is removed or only one part is kept. No part suffices alone.

\begin{table}[ht]
\centering
\footnotesize
\caption{\textbf{Removing any part of the finite-difference subspace from all layers ruins the images; in the \res{8} layers the central weight matters far less.} FID with one part removed or kept. CIFAR-10 values use $5{,}000$ images, FFHQ values $2{,}000$.}
\label{tab:directions}
\setlength{\tabcolsep}{4pt}
\begin{tabular}{@{}llcccc@{}}
\toprule
 & & & Central & First & Neighbor \\
Model & Change & Original & weight & differences & patterns \\
\midrule
CIFAR-10 uncond., VE & only part kept & $6.65$ & $430.4$ & $408.8$ & $416.6$ \\
 & removed, all layers & & $423.3$ & $330.5$ & $437.6$ \\
 & removed, \res{8} only & & $7.61$ & $27.3$ & $42.2$ \\
\midrule
CIFAR-10 cond., VE & only part kept & $6.58$ & $325.7$ & $395.3$ & $414.3$ \\
 & removed, all layers & & $420.8$ & $326.7$ & $400.0$ \\
 & removed, \res{8} only & & $6.97$ & $23.8$ & $31.3$ \\
\midrule
FFHQ, VP & only part kept & $10.16$ & $459.0$ & $455.7$ & $474.1$ \\
 & removed, all layers & & $456.6$ & $361.0$ & $465.1$ \\
 & removed, \res{8} only & & $11.06$ & $70.5$ & $87.4$ \\
\bottomrule
\end{tabular}
\end{table}

In the main model, the central weight holds $12.6\%$ of the energy, the first differences $29.8\%$, and the neighbor patterns $41.3\%$.

With the change restricted to the \res{8} layers, removing one random direction from the main model gives an FID of $9.3\pm3.5$ (ten draws, range $7.09$ to $18.61$, seven of them above $7.61$). Removing the central weight gives $7.61$ with the standard noise and $7.99$ and $7.71$ with two other sets. With $50{,}000$ images, it raises FID from $1.97$ to $3.01$.

\section{Results for stages and single layers}\label{app:layers}

Table~\ref{tab:place64} gives the results for the \res{64} models. When the outer stage is left unchanged and the inner stages keep their six dimensions, the error falls by at most $1.3$ points and FID by $46$ to $91\%$. With five dimensions in the inner stages the error exceeds that of the change in all stages. FID is then higher for the principal components and lower for the largest weights.

In the two CIFAR-10 VE models, PSNR agrees with the order of FID in Table~\ref{tab:place}: it is $23.2$ to $26.9$~dB when only the inner stages are changed and $15.0$ to $15.9$~dB when only the outer stage is.

\begin{table}[ht]
\centering
\small
\caption{\textbf{In the \res{64} models, leaving the outer stage unchanged reduces the loss of image quality much more than the small change in the error suggests.} The number of dimensions kept in the changed layers is given in parentheses. FID uses $2{,}000$ images.}
\label{tab:place64}
\begin{tabular}{@{}lcccc@{}}
\toprule
 & \multicolumn{2}{c}{FFHQ} & \multicolumn{2}{c}{AFHQv2} \\
\cmidrule(lr){2-3}\cmidrule(l){4-5}
Changed stages & Error (\%) & FID & Error (\%) & FID \\
\midrule
\multicolumn{5}{@{}l}{\emph{Principal components of each layer}} \\
\hspace{0.5em}All stages (6) & $17.4$ & $\phantom{0}93.5$ & $14.2$ & $\phantom{0}26.6$ \\
\hspace{0.5em}Inner stages only (6) & $16.1$ & $\phantom{0}32.6$ & $13.0$ & $\phantom{0}14.3$ \\
\hspace{0.5em}Inner stages only (5) & $23.9$ & $175.4$ & $20.8$ & $\phantom{0}54.1$ \\
\hspace{0.5em}Outer stage only (6) & $\phantom{0}1.3$ & $\phantom{0}29.7$ & $\phantom{0}1.2$ & $\phantom{0}13.0$ \\
\hspace{0.5em}Innermost stage only (6) & $\phantom{0}5.5$ & $\phantom{0}13.0$ & $\phantom{0}5.0$ & $\phantom{00}8.0$ \\
\addlinespace
\multicolumn{5}{@{}l}{\emph{Largest weights of each kernel}} \\
\hspace{0.5em}All stages (6) & $\phantom{0}3.7$ & $189.6$ & $\phantom{0}3.9$ & $\phantom{0}71.2$ \\
\hspace{0.5em}Inner stages only (6) & $\phantom{0}3.3$ & $\phantom{0}17.9$ & $\phantom{0}3.5$ & $\phantom{00}8.8$ \\
\hspace{0.5em}Inner stages only (5) & $\phantom{0}6.8$ & $\phantom{0}62.3$ & $\phantom{0}7.2$ & $\phantom{0}15.4$ \\
\bottomrule
\end{tabular}
\end{table}

In the main model, projecting each layer of the \res{16} stage onto its own six principal components causes an error of $4.3\%$ and gives an FID of $11.8$. Projecting only the last convolution onto the six shared principal components gives $110.0$, $108.0$, $110.8$, and $107.4$, and $121.9$ (FFHQ) and $79.6$ (AFHQv2). Projecting all other layers and leaving this one unchanged gives $99.4$, $96.9$, $103.2$, $101.6$, $174.7$, and $171.8$.

\begin{table}[ht]
\centering
\small
\caption{\textbf{In all six models, removing the finite-difference subspace degrades the images far more in the outer stage than in the innermost one.} Energy removed is the share of the total weight energy of the network, equal to the approximation error.}
\label{tab:family}
\setlength{\tabcolsep}{3pt}
\begin{tabular}{@{}lccccc@{}}
\toprule
 & Original & \multicolumn{2}{c}{Outer stage} & \multicolumn{2}{c}{Innermost (\res{8})} \\
\cmidrule(lr){3-4}\cmidrule(l){5-6}
Model & FID & Energy removed & FID & Energy removed & FID \\
\midrule
CIFAR-10 uncond., VE & $\phantom{0}6.65$ & $27\%$ & $397.9$ & $28\%$ & $\phantom{0}42.4$ \\
CIFAR-10 cond., VE & $\phantom{0}6.58$ & $27\%$ & $392.6$ & $28\%$ & $\phantom{0}41.0$ \\
CIFAR-10 uncond., VP & $\phantom{0}6.64$ & $29\%$ & $389.1$ & $25\%$ & $\phantom{0}42.7$ \\
CIFAR-10 cond., VP & $\phantom{0}6.53$ & $29\%$ & $388.5$ & $25\%$ & $\phantom{0}34.7$ \\
FFHQ \res{64}, VP & $10.16$ & $\phantom{0}7\%$ & $429.9$ & $24\%$ & $140.1$ \\
AFHQv2 \res{64}, VP & $\phantom{0}6.73$ & $\phantom{0}7\%$ & $370.9$ & $27\%$ & $177.6$ \\
\bottomrule
\end{tabular}
\end{table}

Table~\ref{tab:family} shows a stronger change, the removal of the finite-difference subspace from one stage. In the four CIFAR-10 models, FID rises $11$ to $14$ times as much for the outer stage as for the innermost one, with a similar error. In the \res{64} models it rises two to three times as much with less than a third of the error. Leaving the first convolution of the outer stage unchanged gives $414.2$ and $414.0$ in the two VE models, as high as changing the whole stage.

\begin{table}[ht]
\centering
\small
\caption{\textbf{In the main model, the outer stage is the most sensitive in total and the \res{16} stage per kernel application.} Increase in FID when one stage is changed, either by removing the finite-difference subspace or by keeping only the three largest weights of each kernel. One application is one kernel used at one pixel position; one layer of the \res{8} stage is applied at \res{16}.}
\label{tab:stages}
\setlength{\tabcolsep}{4pt}
\begin{tabular}{@{}lcccccc@{}}
\toprule
 & & & \multicolumn{2}{c}{Increase in FID} & \multicolumn{2}{c}{Increase per $10^9$ applications} \\
\cmidrule(lr){4-5}\cmidrule(l){6-7}
Stage & Kernels & Energy & Subspace & Three largest & Subspace & Three largest \\
 & ($10^6$) & share & removed & weights kept & removed & weights kept \\
\midrule
\res{32} & $1.57$ & $33\%$ & $391.3$ & $73.4$ & $243$ & $\phantom{0}46$ \\
\res{16} & $1.77$ & $34\%$ & $194.2$ & $55.0$ & $428$ & $121$ \\
\res{8}  & $1.97$ & $33\%$ & $\phantom{0}35.7$ & $10.1$ & $258$ & $\phantom{0}73$ \\
\bottomrule
\end{tabular}
\end{table}

Table~\ref{tab:stages} gives the increase in FID for all three stages and two kinds of change. Keeping the three largest weights of each kernel and deleting the other six gives the same order of the stages as removing the finite-difference subspace. The total increase differs between the \res{32} and \res{8} stages by a factor of $11$ when the subspace is removed and $7$ when small weights are deleted. Per kernel application, the three stages lie within factors of $1.8$ and $2.7$. An FID near $400$ corresponds to images without recognizable content, so the first comparison has reached the end of the scale at \res{32}; the second, with FIDs of $17$ to $80$, has not.

With $50{,}000$ images, removing the finite-difference subspace from the \res{32}, \res{16}, and \res{8} stages gives FIDs of $397.1$, $196.3$, and $36.9$. In the \res{64} models of Table~\ref{tab:family}, the \res{64}, \res{32}, \res{16}, and \res{8} stages hold $9$, $28$, $33$, and $30\%$ of the energy (FFHQ) and $8$, $27$, $32$, and $33\%$ (AFHQv2).

The values behind Figure~\ref{fig:layers} are in the supplementary material. The median increase in FID at \res{32}, \res{16}, and \res{8} is $23.5$, $18.5$, and $1.5$ in the main model and $23.1$, $13.7$, and $0.5$ in the class-conditional VE model. Layers at \res{8} raise FID less than layers at either higher resolution (one-sided exact Mann--Whitney tests \citep{mann1947test}, $p<0.002$ in all four comparisons). This also holds without the two most sensitive layers, which are the first two \res{32} layers in the network ($p=0.003$ in the main model). Only within the \res{8} stage do layers with more energy raise FID more (Spearman correlations $0.83$ and $0.90$). The two models agree on which layers matter (Spearman correlation $0.92$). With $20{,}000$ images, the ten \res{8} layers keep nearly the same order.

\section{Implementation}\label{app:implementation}

All experiments use the exponential moving average weights stored in the released checkpoints and the EDM code for sampling and FID. The sampler is Algorithm~2 of \citet{karras2022edm} without added noise, with $18$ steps between noise levels $0.002$ and $80$ and $\rho=7$, which amounts to $35$ network evaluations. We use the same setting for the \res{64} models, whose published FIDs were obtained with more steps. Images are clipped and converted to eight bits before the Inception network. Initial noise uses seeds $0$ to $4{,}999$ (or $0$ to $1{,}999$), and the EDM code draws the class labels from the same seeds. Random subspaces come from the QR decomposition of a Gaussian matrix with seeds $0$ to $9$. FID was computed on a single NVIDIA RTX PRO 2000 GPU; the images in Figures~\ref{fig:concept} and~\ref{fig:samples} have seeds $3$ to $5$ and $0$ to $7$. PSNR is computed for each image from the mean squared difference of its eight-bit values, with a peak of $255$, and averaged over seeds $0$ to $999$.

\end{document}